\documentclass[10pt,twocolumn,letterpaper]{article}

\usepackage[T1]{fontenc} 
\usepackage{cvpr}

\usepackage{cuted} 

\usepackage{currfile} 

\usepackage{caption} 

\usepackage{booktabs}
\usepackage{array}
\usepackage{multirow}

\usepackage{algorithm}
\usepackage{algpseudocode}
\makeatletter
\g@addto@macro\fs@ruled{\def\@fs@pre{\normalcolor\hrule height.8pt depth0pt \kern2pt}}
\makeatother
\usepackage{colortbl} 
\newcommand{\pv}[1]{\textcolor{gray}{#1}}

\definecolor{tablebest}{RGB}{220,235,222}
\definecolor{tablesecond}{RGB}{245,248,232}
\newcommand{\bestscore}[1]{\cellcolor{tablebest}\textcolor{black}{\textbf{#1}}}
\newcommand{\secondscore}[1]{\cellcolor{tablesecond}\textcolor{black}{\underline{#1}}}
\DeclareRobustCommand{\bestlegend}[1]{{\setlength{\fboxsep}{1pt}\colorbox{tablebest}{\strut #1}}}
\DeclareRobustCommand{\secondlegend}[1]{{\setlength{\fboxsep}{1pt}\colorbox{tablesecond}{\strut #1}}}

\usepackage{etoc} 
\usepackage[most]{tcolorbox} 

\definecolor{cvprblue}{rgb}{0.21,0.49,0.74}

\definecolor{cvprblue}{rgb}{0.21,0.49,0.74}
\usepackage[pagebackref,breaklinks,colorlinks,allcolors=cvprblue]{hyperref}
\usepackage[capitalize,nameinlink]{cleveref}
\AtEndPreamble{%
  \crefname{figure}{Fig.}{Figs.}\Crefname{figure}{Fig.}{Figs.}%
  \crefname{table}{Tab.}{Tabs.}\Crefname{table}{Tab.}{Tabs.}%
  \crefname{section}{Sec.}{Secs.}\Crefname{section}{Sec.}{Secs.}%
  \crefname{subsection}{Sec.}{Secs.}\Crefname{subsection}{Sec.}{Secs.}%
  \crefname{subsubsection}{Sec.}{Secs.}\Crefname{subsubsection}{Sec.}{Secs.}%
  \crefname{appendix}{Sec.}{Secs.}\Crefname{appendix}{Sec.}{Secs.}%
  \crefname{subappendix}{Sec.}{Secs.}\Crefname{subappendix}{Sec.}{Secs.}%
  \crefname{subsubappendix}{Sec.}{Secs.}\Crefname{subsubappendix}{Sec.}{Secs.}%
  \crefname{equation}{Eq.}{Eqs.}\Crefname{equation}{Eq.}{Eqs.}%
  \crefname{algorithm}{Alg.}{Algs.}\Crefname{algorithm}{Alg.}{Algs.}%
}

\def\confName{CVPR}
\def\confYear{2027}

\title{Thinking with Spatial Evidence: 3D-Grounded Evidence Learning for\\ Video Spatial Understanding}

\author{%
Deheng Zhang$^{1}$\quad
Letian Shi$^{1}$\quad
Sayan Deb Sarkar$^{2}$\quad
Runyi Yang$^{1}$\quad
Yuqian Fu$^{4}$\\
Lei Sun$^{1}$\quad
Kanzhi Wu$^{3}$\quad
Luc Van Gool$^{1}$\quad
Ajad Chhatkuli$^{1,\dagger}$\quad
Danda Pani Paudel$^{1,\dagger}$\\
{\small $^{1}$INSAIT, Sofia University ``St. Kliment Ohridski''\quad
$^{2}$Stanford University\quad $^{3}$vivo Mobile Communication Co., Ltd\quad $^{4}$KAUST}
}

\begin{document}
\etocdepthtag.toc{main} 
\maketitle
\begingroup
\renewcommand{\thefootnote}{\fnsymbol{footnote}}
\footnotetext[2]{Equal supervision.}
\endgroup
\begin{strip}
\vspace{-5\baselineskip}
\centering
\includegraphics[width=\textwidth]{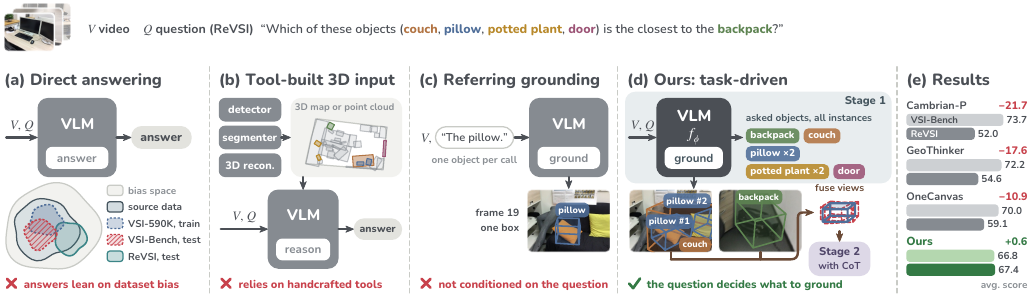}
\captionsetup{hypcap=false}
\captionof{figure}{\textbf{Video spatial reasoning with 3D evidence.} {(a)} Direct answering methods leave evidence implicit and can exploit biases. {(b)} Tool-built 3D input methods need hand-designed pipelines. {(c)} Referring grounding leaves question-level evidence selection unspecified. {(d)} Ours learns task-driven 3D boxes for evidence-conditioned spatial reasoning. {(e) Results compare three prior models with our role-specific model in \cref{tab:main}.} The signed numbers give ReVSI accuracy minus VSI-Bench accuracy.}
\captionsetup{hypcap=true}
\label{fig:teaser}
\end{strip}

\begin{abstract}
Video spatial reasoning requires models to integrate visual information across frames to understand spatial relationships. Models trained with final-answer-only supervision can exploit biases in the training distribution without learning to identify the visual evidence that supports their predictions. This motivates explicit supervision of both \textbf{what} spatial evidence a model should extract and \textbf{how} it should reason from that evidence. We present \textbf{Thinking with Spatial Evidence}, a framework for learning task-driven 3D evidence grounding and spatial question answering by reasoning on the same geometric evidence. Our approach decomposes spatial question answering into two stages. First, the vision-language model (VLM) predicts task-driven object instances as frame-wise oriented 3D bounding boxes. Using estimated camera poses, these predictions are aligned and fused into a shared reference coordinate frame. Second, the VLM answers the question based on both the video and the predicted 3D evidence. We supervise evidence grounding and evidence-conditioned spatial reasoning with stage-specific objectives. For evidence grounding, we combine structured-output supervision with a multi-view reprojection objective that enforces geometric consistency across views. For question answering, we distill geometric computation rules into the answering VLM through chain-of-thought (CoT) supervision, and generate response from the video, question, and boxes. {Compared with a direct-answer-only baseline, our model improves performance by 13.1 points on ReVSI.} By directly supervising the 3D evidence underlying spatial answers, Thinking with Spatial Evidence teaches models not only to predict the correct answer, but also to identify and reason from the spatial evidence. Our code, checkpoints will be publicly available.
Project page: \url{https://insait-institute.github.io/EvidenceThinker/}.
\end{abstract}

\section{Introduction}
\label{sec:introduction}

Video spatial reasoning connects visual perception to physical action, enabling agents to infer scene geometry and object relationships for navigation and manipulation~\cite{chen2024spatialvlm,OpenEQA2023,song2025robospatial,li2026bridging,lin2026la4vla,lin2026evo,wang2026afford}. Answering spatial questions about a video requires more than recognizing objects in individual frames. To determine whether a chair or a sofa is closer to a table, for example, a model must identify the relevant object instances, associate their observations across viewpoints, and compare their positions in a common spatial frame. Video spatial reasoning benchmarks, such as VSI-Bench~\cite{yang2024thinking}, evaluate these capabilities through tasks including object counting, distance estimation, size comparison, and directional reasoning. When training relies only on final answers, however, the supervision specifies the desired outcome without identifying the visual evidence that supports it. A correct prediction therefore does not necessarily indicate that the model has recovered the relevant spatial information, it may instead reflect overfitting to language-based shortcuts.

This gap allows models to exploit hidden statistical regularities instead of reasoning on the observed scene. Question patterns, object categories, and answer frequencies can provide shortcuts when similar biases persist across training and evaluation~\cite{si2022vqacp}. Recent work~\cite{brown2026benchmark} has exposed such non-visual shortcuts, while ReVSI~\cite{zhang2026revsi} revisits spatial evaluation by correcting geometric annotations, verifying visual evidence, and reducing evaluation bias. These findings motivate a fundamental learning principle: \textit{Models should learn both what spatial evidence supports an answer and how to reason from it, instead of relying solely on answer supervision.}

We realize this principle through \textbf{task-driven 3D evidence}, where the question determines which object instances must be grounded, and their spatial arrangement provides the basis for a learned reasoning. As illustrated in Fig.~\ref{fig:teaser}, (a) direct answering~\cite{yang2025cambrians, yang2026cambrianp,yang2025vst,ouyang2025spacer} leaves evidence implicit, (b) external perception pipelines construct geometric evidence without teaching the VLM to recover it~\cite{yeung2026split, chen2026spatialcode,dai2026sagent}, and (c) referring or 3d visual grounding localizes specified objects without explicitly learning to identify all necessary evidence~\cite{zheng2025vgllm,li2026vlmie3d,man2025locateanything3d}. In contrast, (d) our approach jointly learns to recover question-relevant 3D evidence and reason with the resulting 3D evidence.

We present \textbf{Thinking with Spatial Evidence}, a framework that learns to extract task-driven 3D evidence from video and answers spatial questions by reasoning on the recovered evidence. 
Our framework decomposes spatial question answering into two inference stages. In the first stage, the VLM receives the video and question and predicts frame-indexed, oriented 3D boxes for task-driven instances as evidences. Each prediction is expressed in the coordinate system of its corresponding camera frame. We use only the estimated camera poses to transform these predictions into the first sampled frame's coordinate system, and fuse same instance observations into a single evidence box. In the second stage, the VLM receives the question, the original video, and the fused 3D evidence. It generates explicit calculation steps followed by the final answer, thus connecting the geometric evidence with the reasoning and the answer. We train evidence grounding, by teaching the model to predict instance IDs, frame indices, and box parameters. We complement this token-level objective with a multi-view reprojection loss that encourages predictions of the same instance to agree after transformation across views. For the supervision of the question answering, we use a deterministic rule executor that computes a chain of thought (CoT) and an answer from the exact boxes supplied to the model. The CoT exposes intermediate quantities and geometric decisions, such as displacement vectors, distances, and directional tests. We supervise the answering VLM on the complete CoT and final answer.

By explicitly learning to ground spatial evidence before answering, Thinking with Spatial Evidence reduces reliance on dataset-specific biases and encourages reasoning over scene geometry. This is reflected in its strong generalization from VSI-Bench to the ReVSI benchmark, achieving the relatively small performance gap among evaluated methods while also attaining state-of-the-art ReVSI accuracy among open-sourced models. We also show our model reduces shortcut reliance through question-bias analysis and blind VLM evaluation. The explicit 3D box interface further allows us to distinguish failures in evidence grounding from those in downstream reasoning. This gives us a scientific insight: Spatial evidence should be evaluated by its sufficiency for the task, not solely by its geometric precision. Ablations confirm the importance of learning both capabilities: removing the CoT supervision reduces performance by 3.2 points, while bypassing evidence grounding through direct-answer training leads to a 13.1-point drop.

Our contributions are threefold:
\begin{itemize}
  \item We introduce \textbf{Thinking with Spatial Evidence}, a framework that connects task-driven 3D evidence grounding with evidence-conditioned spatial reasoning.
   \item We supervise VLM with 3D evidence grounding and evidence-conditioned spatial reasoning without point cloud supervision. We combine structured 3D box supervision and multi-view consistency with CoT supervision, thus instilling geometric reasoning into a unified two-stage framework.
    \item We demonstrate that learning explicit spatial evidence improves generalization under curated dataset, and substantially narrows the cross-benchmark performance gap.
\end{itemize}

%
%

\section{Related Work}
\label{sec:related_work_box_story}

\subsection{Video Spatial Reasoning and Evaluation}
Video spatial reasoning has been extensively studied through benchmarks~\cite{yang2024thinking,yang2025mmsi,yeh2026seeing,li2025viewspatial,zhang2025flatland}, assessing fundamental spatial capabilities, including object counting, distance estimation, size comparison, directional reasoning, and room geometry understanding. Subsequent works~\cite{zhang2025dsi,lin2025mmsivideo,zhou2025vlm4d} extend evaluation to dynamic reasoning, while long-horizon benchmarks~\cite{yang2025cambrians,zhang2026gst,lin2025ostbench} examine persistent counting, spatial recall, and global scene understanding. EgoNight~\cite{zhang2026egonight} further studies egocentric spatial understanding under low-light conditions. Recently \cite{brown2026benchmark,zhang2026revsi,min2026whyfarlooksup,sousa2026spatialchain} further improve evaluation reliability by reducing dataset biases, correcting geometric annotations, and verifying visual evidence. Grounding-based benchmarks~\cite{wang2024embodiedscan} provide complementary diagnostics beyond final-answer accuracy. ScanRefer~\cite{chen2020scanrefer} and Multi3DRefer~\cite{zhang2023multi3drefer} evaluate language-guided 3D object grounding, while ScanQA~\cite{azuma2022scanqa} and MMScan~\cite{lyu2024mmscan} extend grounding to scene-level question answering. For video inputs, SR-3D-Bench~\cite{cheng2025sr3d} studies region-prompted spatial reasoning, while VideoZeroBench~\cite{meng2026videozero} pairs long-video QA with spatio-temporal evidence verification. In our evaluation, we complement ReVSI answer accuracy with task-driven 3D evidence, assessing the recovery of task-driven instances and their geometry.

\subsection{Spatial Understanding and Reasoning}
Spatial reasoning models~\cite{yang2025cambrians,yang2025vst,ouyang2025spacer,cai2026sensenovasi,brown2025simsv,li2026spatialladder} learn from large-scale spatial supervision or verifiable rewards. Other approaches~\cite{wu2025spatialmllm,zhang2026spatialstack,yang2026cambrianp,li2026geothinker,li2026geothinkerf,zheng2025video3dllm,wang2025ross3d,yeh2026beyond3dvqa} enrich visual representations with geometric features and auxiliary geometric objectives.
For explicit reasoning, SpatialVLM~\cite{chen2024spatialvlm} composes spatial queries, while SpatialCoT~\cite{liu2025spatialcot} combines coordinate alignment with grounded reasoning for embodied planning.
SpatialReasoner~\cite{ma2025spatialreasoner} connects perception, computation, and reasoning through explicit 3D representations and separately analyzes perception and reasoning errors.
Related methods organize reasoning around structured scene representations~\cite{chen2026spatialcode,gao2026map2thought,hua2026trace,chen2026egomind,qi2026gpt4scene,zhu2025struct2d} or guide intermediate spatial states through supervision and rewards~\cite{batra2025spatialthinker,choi2026drmv3d,jang2026trace4d,shao2024viscot,wang2025n3dvlm,luaffin}.
Structured or tool-assisted computation provides another route~\cite{dai2026sagent,zhang2026think3d,sun2026cross,gupta2023visprog,suris2023vipergpt,marsili2025vadar}, while \cite{li2026spatialopsd} distills verified agent traces into tool-free reasoning.
Our method supervises question-relevant, instance-level 3D evidence recovery together with geometric calculation traces generated by a deterministic rule executor.

\subsection{Geometry-Aware Video-Language Models}
Geometry-aware VLMs fuse semantic visual representations with geometric features for better spatial reasoning~\cite{hong20233dllm,chen2023ll3da,chen2024grounded3dllm}. VGGT~\cite{wang2025vggt} provides multi-view geometric priors, while LocateAnything3D~\cite{man2025locateanything3d} studies autoregressive 3D detection from a single image and VLM-IE3D~\cite{li2026vlmie3d} combines implicit geometry features with explicit reconstructed attributes. Among video models, VG-LLM~\cite{zheng2025vgllm} supports 3D detection and referring grounding, but its spatial QA formulation does not explicitly require predicting the complete set of task-driven boxes before answering. GS-Reasoner~\cite{chen2025gsreasoner} connects grounding and answering through 3D boxes in CoT, while fusing point-cloud geometry with visual features. SR-ReaL~\cite{ji2026srreal} jointly trains language-only and detect-then-reason paths, using region tokens to predict 3D centers or boxes before geometric inference. Our focus is task-driven, oriented 3D evidence grounding from RGB video and supervised geometric computation over the fused boxes, with grounding and answering evaluated separately.
\section{Methodology}
\label{sec:method_box_story}

\begin{figure*}[t]
\centering
\includegraphics[width=\textwidth]{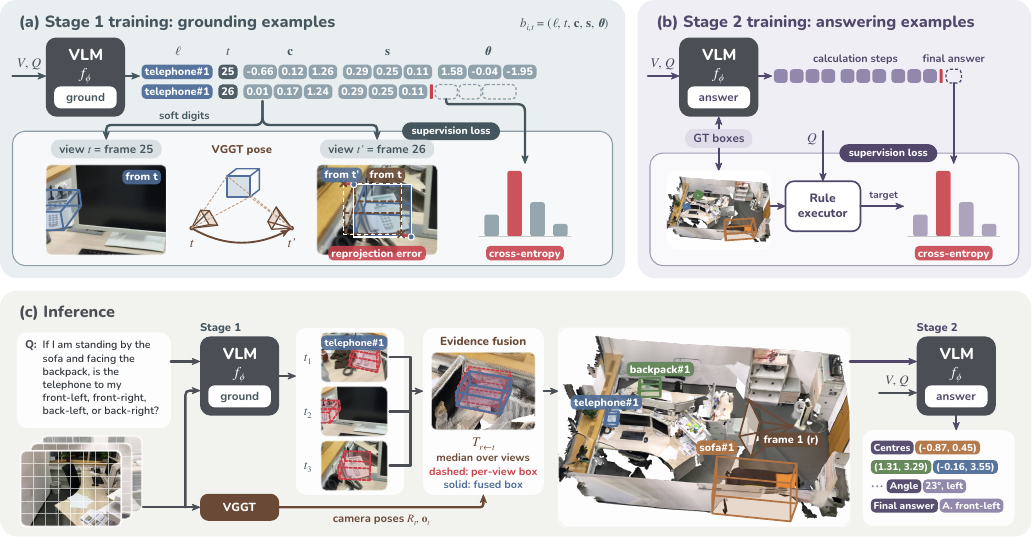}
\caption{\textbf{Method overview.} {(a) Grounding} uses cross-entropy and reprojection supervision{. (b) Answering} learns rule-generated calculation traces and answers from ground-truth boxes. {(c) Frame-local} boxes are aligned and fused with VGGT poses, then read as text with the question and video for answering.}
\label{fig:method_overview}
\vspace{-1.5em}
\end{figure*}

\subsection{Preliminaries}
\label{sec:preliminaries}
Given $N$ sampled RGB frames $V=\{I_t\}_{t\in\mathcal T}$, with $|\mathcal T|=N$, and a question $Q$, {VG-LLM~\cite{zheng2025vgllm} formulates 3D visual grounding as predicting a frame index $t$ and an oriented 3D bounding box in that frame's camera coordinate system. The box is represented as $(\mathbf c,\mathbf s,\boldsymbol\theta)$, where $\mathbf c\in\mathbb R^3$ gives its centre, $\mathbf s\in\mathbb R_+^3$ gives its edge lengths, and $\boldsymbol\theta=(\theta_z,\theta_x,\theta_y)$ gives its rotation angles. The numerical values are serialized as plain text with two decimal places. We use this camera-local box parameterization, with centres and {edge} lengths measured in metres. The intrinsic Z-X-Y Euler convention defines the box rotation as {$R_{\mathrm{ZXY}}(\boldsymbol\theta)=R_z(\theta_z)R_x(\theta_x)R_y(\theta_y)$}, where $R_x$, $R_y$, and $R_z$ are axis-rotation matrices. VGGT~\cite{wang2025vggt} estimates camera-to-world poses $(R_t,\mathbf o_t)$ from the RGB frames, where $R_t$ and $\mathbf o_t$ denote rotation and translation. These poses allow camera-local boxes to be transformed into a {shared reference camera frame} for cross-frame alignment and fusion.}

\subsection{Problem Formulation}
Given video $V$ and question $Q$, we decompose video spatial reasoning into two stages:
\begin{equation}
    \begin{aligned}
    \widehat{\mathcal B}^{\mathrm{local}}_Q
        &=f_{\phi}\!\left(V,Q;p_{\mathrm{ground}}\right),\\
    {(\hat C,\hat A)}
        &=f_{\phi}\!\left(
        V,Q,\widehat{\mathcal B}_Q;
        p_{\mathrm{answer}}\right).
    \end{aligned}
    \label{eq:two_stage_factorization}
\end{equation}
Here, $f_{\phi}$ denotes a VLM with parameters $\phi$; the role-specific configuration trains a separate VLM for Stage~2. $\hat C$ is the generated calculation trace and $\hat A$ is the final answer.
The prompts $p_{\mathrm{ground}}$ and $p_{\mathrm{answer}}$ {select the stage and} specify its required output. The first inference outputs frame-indexed 3D boxes in the coordinate systems of their respective cameras.
These local frame predictions are transformed and fused into a reference-camera-frame set $\widehat{\mathcal B}_Q$ before the second inference. {Questions outside the five object-question families (object counting, absolute distance, object size, relative distance, and relative direction), such as room size and route planning, and object questions without Stage~1 boxes are answered by the Stage~2 VLM directly from $V$ and $Q$, without boxes.} Fig.~\ref{fig:method_overview} shows both training examples and the inference pipeline.

\subsection{Task-Driven 3D Evidence}
 We call an observed instance task-driven when it matches an evidence object specified by the question. For example, asking whether the chair or sofa is closer to the table requires chair, sofa, and table as evidence objects. Let $\mathcal S_i\subseteq\mathcal T$ be the selected evidence-frame set for a task-driven instance, with $t\in\mathcal S_i$ indexing each frame observing it.
Here, $i\in\{1,\ldots,M_Q\}$ indexes the $M_Q$ distinct instances, and $\hat\ell_i$ is the instance ID identifying instance $i$ across its evidence frames.
For each instance--frame pair $(i,t)$, {$f_{\phi}$} predicts a camera-local record
\begin{equation}
    \hat b_{i,t}=
    \left(\hat\ell_i,t,\hat{\mathbf c}_{i,t},
    \hat{\mathbf s}_{i,t},\hat{\boldsymbol\theta}_{i,t}\right),
    \label{eq:evidence_boxes}
\end{equation}
where $\hat{\mathbf c}_{i,t}\in\mathbb R^3$ is the box centre, $\hat{\mathbf s}_{i,t}\in\mathbb R_+^3$ gives its three edge lengths, and $\hat{\boldsymbol\theta}_{i,t}\in\mathbb R^3$ specifies its orientation. Fig.~\ref{fig:method_overview}(a) gives one example. The centre and orientation are expressed in frame $t$'s camera coordinate system. These records form the collection $\widehat{\mathcal B}^{\mathrm{local}}_Q$, with $\hat b_{i,t}\in\widehat{\mathcal B}^{\mathrm{local}}_Q$ and $\sum_{i=1}^{M_Q}|\mathcal S_i|$ records in total. When a description matches multiple observed instances, we represent them as separate candidates with distinct instance IDs.

\subsection{Training}
We define separate objectives for evidence grounding and evidence-conditioned spatial reasoning.

\paragraph{Stage 1: Evidence grounding.}
We supervise frame-local evidence prediction with structured-output cross-entropy and the reprojection loss.
The geometric transformations use the VGGT poses $(R_t,\mathbf o_t)$ of Sec.~\ref{sec:preliminaries}. Let $y_{1:L}$ denote the target structured response, including instance IDs, frame indices, box parameters, and formatting tokens.
We supervise the complete response with next-token cross-entropy:
\begin{equation}
    \mathcal L_{\mathrm{CE}}
    =-\frac{1}{L}\sum_{\tau=1}^{L}
    \log p_{\phi}\!\left(
    y_{\tau}\mid V,Q,p_{\mathrm{ground}},y_{<\tau}\right).
    \label{eq:box_ce}
\end{equation}
To make the geometric objective differentiable, we recover soft box parameters from the expected values of the digit-token logits under teacher forcing.
The eight corners of a predicted box in view $t$ are
\begin{equation}
    \hat{\mathbf X}_{i,t,m}
    =\hat{\mathbf c}_{i,t}
    +R_{\mathrm{ZXY}}(\hat{\boldsymbol\theta}_{i,t})
    \operatorname{diag}(|\hat{\mathbf s}_{i,t}|)\boldsymbol\sigma_m,
    \quad
    \boldsymbol\sigma_m\in\left\{\pm\tfrac12\right\}^{3}.
    \label{eq:box_corners}
\end{equation}
For distinct evidence frames $t,t'\in\mathcal S_i$, we use the VGGT-predicted poses to transform corners from frame $t$ to frame $t'$:
\begin{equation}
    \hat{\mathbf X}_{i,t\rightarrow t',m}
    =R_{t'}^{\top}\!\left(
    R_t\hat{\mathbf X}_{i,t,m}
    +\mathbf o_t-\mathbf o_{t'}\right).
    \label{eq:cross_view_corners}
\end{equation}
For a camera-frame corner $(x,y,z)$, we use the stabilized normalized projection $(u,v)$ and define $e(\mathbf X)=[u_{\min},v_{\min},u_{\max},v_{\max}]$ over the eight projected corners.
For the set $\mathcal P$ of valid ordered view pairs $(i,t,t')$ that observe the same instance, the reprojection loss is
\begin{equation}
    \mathcal L_{\mathrm{reproj}}
    =\frac{1}{|\mathcal P|}
    \sum_{(i,t,t')\in\mathcal P}
    \frac{1}{4}\left\|
    e(\hat{\mathbf X}_{i,t\rightarrow t'})
    -e(\hat{\mathbf X}_{i,t'})
    \right\|_1.
    \label{eq:multi_view_reprojection}
\end{equation}
Pairs are included only when both views have valid poses and the target box corners remain in front of the corresponding cameras.
The first-stage objective is
\begin{equation}
    \mathcal L_{\mathrm{stage1}}
    =\mathcal L_{\mathrm{CE}}
    +\lambda_{\mathrm{reproj}}\mathcal L_{\mathrm{reproj}}.
    \label{eq:stage1_objective}
\end{equation}
The coefficient $\lambda_{\mathrm{reproj}}$ controls the strength of geometric consistency.
The cross-entropy term teaches the structured output and target values, while the reprojection term encourages the same instance to induce consistent image-space geometry across views. During optimization, we stop the gradient for box centre and extent, and only optimize the box orientation. Using VGGT poses, the reprojection loss encourages cross-view box consistency for inference-time fusion.

\paragraph{Stage 2: Evidence-conditioned spatial reasoning.}
As shown in Fig.~\ref{fig:method_overview} (b), Stage~2 teaches the VLM how to use the recovered object geometry. For each training question $Q$, we supply the ground-truth boxes of the asked objects, expressed in the reference camera frame. Let $\mathcal B_Q$ denote this box set. A deterministic rule executor $\mathcal R$ computes a calculation trace $C$ and a final answer $A_{\mathcal R}$ from these boxes:
\begin{equation}
    (C,A_{\mathcal R})=\mathcal R(Q,\mathcal B_Q).
    \label{eq:rule_chain_target}
\end{equation}
The chain shows the operation needed to answer the question and its intermediate results. Other chains enumerate instances, compare dimensions, or determine relative directions from displacement vectors. Both the chain and the final answer are computed from the supplied boxes, keeping the supervision consistent with the geometric evidence.

During reasoning, the input is the video $V$, the question $Q$, and the boxes $\mathcal B_Q$. Let $y_{1:L}$ be the target tokens containing the calculation trace followed by the final answer. We supervise every output token with next-token cross-entropy:
\begin{equation}
    \mathcal L_{\mathrm{stage2}}
    =-\frac{1}{L}\sum_{\tau=1}^{L}
    \log p_{\phi}\!\left(
    y_\tau\mid V,Q,\mathcal B_Q,p_{\mathrm{answer}},y_{<\tau}\right).
    \label{eq:stage2_distillation}
\end{equation}
Training uses ground-truth boxes, whereas evaluation uses the predicted and fused Stage~1 boxes.

\subsection{Inference}
As shown in Fig.~\ref{fig:method_overview} (c), Stage~1 predicts frame-indexed 3D boxes $\widehat{\mathcal B}^{\mathrm{local}}_Q$ from video $V$ and question $Q$. {Using VGGT poses, we align predictions to the first sampled frame's camera coordinate system and fuse boxes assigned to the same instance.} Stage~2 generates a calculation trace and a final answer from the video, the question, and the fused boxes $\widehat{\mathcal B}_Q$. Fusion details are provided in the supplementary.


\section{Experiments}
\label{sec:experiments}
\begin{table*}[t]
\centering
\caption{\textbf{Performance comparisons on ReVSI.} \bestlegend{Green}/\textbf{bold} and \secondlegend{yellow}/\underline{underlined}: best/second locally evaluated ReVSI average scores, excluding variants. $\Delta_{\text{VSI}}$ is ReVSI minus VSI-Bench. $^{*}$ means the model is tested by ourselves. Geo.\ feat. is the geometry encoder whose latent features enter the model input. Geo.\ input is explicit geometry used by the system at ReVSI inference. Ours uses VGGT poses outside the model to fuse its predicted boxes. $^{\dagger}$Geometric rules executed on the Stage~1 boxes in place of Stage~2.}
\label{tab:main}
\setlength{\tabcolsep}{3.0pt}
\renewcommand{\arraystretch}{0.87}
\footnotesize
\resizebox{\linewidth}{!}{%
\begin{tabular}{lccc|cccc|ccc|ccc}
\toprule
 & & & & \multicolumn{4}{c|}{Numerical Answer (MRA)} & \multicolumn{3}{c|}{Multiple-Choice Answer (Acc.)} & \multicolumn{3}{c}{Average} \\
Method & Frames / Rate & \shortstack{Geo.\\feat.} & \shortstack{Geo.\\input} & Obj. Count & Abs. Dist. & Obj. Size & Room Size & Rel. Dist. & Rel. Dir. & Route Plan & ReVSI & \textcolor{gray}{VSI-Bench} & $\Delta_{\text{VSI}}$ \\
\midrule
\multicolumn{14}{l}{\textit{General models}} \\
GPT-5.2~\cite{openai2025gpt52} & 64 & $\times$ & -- & 56.2 & 41.5 & 73.9 & 63.0 & 48.4 & 34.9 & 38.2 & 50.9 & \pv{49.2} & $+1.7$ \\
Gemini 3 Pro~\cite{google2025gemini3pro} & 1 FPS & $\times$ & -- & 60.1 & 54.7 & 79.3 & 51.9 & 68.1 & 56.0 & 56.4 & 60.9 & \pv{60.5} & $+0.4$ \\
LLaVA-Video-7B~\cite{zhang2024llavavideo} & 64 & $\times$ & -- & 31.3 & 1.4 & 52.5 & 16.7 & 38.3 & 33.3 & 38.4 & 30.3 & \pv{35.6} & $-5.3$ \\
InternVL3.5-8B~\cite{wang2025internvl35} & 64 & $\times$ & -- & 43.3 & 54.6 & 64.2 & 47.6 & 45.0 & 36.3 & 44.4 & 47.9 & \pv{56.3} & $-8.4$ \\
Qwen2.5-VL-7B~\cite{bai2025qwen25vl}  & 64 & $\times$ & -- & 34.5 & 20.1 & 46.9 & 39.5 & 32.2 & 33.8 & 35.2 & 34.6$^{*}$ & \pv{38.1$^{*}$} & $-3.5$ \\
Qwen3-VL-8B~\cite{bai2025qwen3vl} & 64 & $\times$ & -- & 38.4 & 48.5 & 68.8 & 42.0 & 54.8 & 38.6 & 36.4 & 46.8$^{*}$ & \pv{57.5$^{*}$} & $-10.7$ \\
Qwen3.5-9B~\cite{qwen2026qwen35} (base model)& 64 & $\times$ & -- & 35.6 & 58.4 & 65.0 & 45.5 & 57.1 & 46.3 & 44.5 & 50.4$^{*}$ & \pv{60.5$^{*}$} & $-10.1$ \\
\midrule
\multicolumn{14}{l}{\textit{Spatial models}} \\
SpaceR-7B~\cite{ouyang2025spacer} & 32 & $\times$ & -- & 30.7 & 34.5 & 52.0 & 18.6 & 22.8 & 34.5 & 20.2 & 30.5 & \pv{45.6} & $-15.1$ \\
VST-7B-SFT~\cite{yang2025vst} & 4 FPS & $\times$ & -- & 35.4 & 52.6 & 67.9 & 47.2 & 49.2 & 36.9 & 35.4 & 46.4 & \pv{60.6} & $-14.2$ \\
Cambrian-S-7B~\cite{yang2025cambrians} & 128 & $\times$ & -- & 48.4 & 60.5 & 65.5 & 46.7 & 37.1 & 48.5 & 37.0 & 49.1 & \pv{67.5} & $-18.4$ \\
VLM-3R-7B~\cite{fan2025vlm3r} & 32 & CUT3R & -- & 41.6 & 61.6 & 64.8 & 52.5 & 46.5 & 49.5 & 34.1 & 50.1 & \pv{60.9} & $-10.8$ \\
GeoThinker-F~\cite{li2026geothinkerf} & 128 & $\times$ & -- & 36.4 & 65.2 & 66.1 & 56.2 & 45.9 & 46.1 & 38.5 & 50.6 & \pv{72.4} & $-21.8$ \\
Cambrian-P-7B~\cite{yang2026cambrianp} & 128 & $\times$ & -- & 41.4 & 68.3 & 66.7 & 45.9 & 40.2 & 48.7 & 53.1 & 52.0 & \pv{73.7} & $-21.7$ \\
Omni-View-7B~\cite{hu2025omniview} & 64 & $\times$ & -- & 43.2 & 50.3 & 65.2 & 50.1 & 46.0 & 37.3 & 42.1 & 47.7$^{*}$ & \pv{55.4} & $-7.7$ \\
GS-Reasoner~\cite{chen2025gsreasoner} & 64 & Sonata & point cloud
& 56.2 & 80.6 & 69.4 & 58.4 & 47.7 & 41.4 & 52.6 & 58.1$^{*}$ & \pv{64.7} & $-6.6$ \\
OneCanvas-8B~\cite{baranowski2026onecanvas} & 64 & $\times$ & GT depth, GT pose & 38.5 & 76.3 & 70.5 & 64.8 & 45.6 & 50.2 & 68.0 & 59.1$^{*}$ & \pv{70.0} & $-10.9$ \\
\midrule
\multicolumn{14}{l}{\textit{VGGT feature-fusion models (64-frame protocol)}} \\
Spatial-MLLM-4B-820k~\cite{wu2025spatialmllm} & 64 & VGGT & -- & 51.8 & 43.7 & 54.2 & 32.8 & 28.7 & 38.1 & 42.1 & 41.6$^{*}$ & \pv{53.0} & $-11.4$ \\
VG-LLM-8B~\cite{zheng2025vgllm} & 64 & VGGT & -- & 35.9 & 53.2 & 56.2 & 46.3 & 54.6 & 36.1 & 42.9 & 46.5$^{*}$ & \pv{50.7} & $-4.2$ \\
SpatialStack-4B~\cite{zhang2026spatialstack} & 64 & VGGT & -- & 32.5 & 53.8 & 55.0 & 47.8 & 38.9 & 46.3 & 45.3 & 45.7$^{*}$ & \pv{60.9} & $-15.2$ \\
GeoThinker-8B~\cite{li2026geothinker} & 64 & VGGT & -- & 36.5 & 71.9 & 67.5 & 56.5 & 61.5 & 48.4 & 39.7 & 54.6$^{*}$ & \pv{72.2$^{*}$} & $-17.6$ \\
\midrule
\multicolumn{14}{l}{\textit{Our method and variants}} \\
Baseline finetuned with direct answer & 64 & $\times$ & -- & 39.3 & 61.0 & 66.9 & 54.9 & 57.2 & 46.0 & 54.7 & 54.3\,{\scriptsize($-13.1$)} & \pv{66.9\,{\scriptsize($+0.1$)}} & $-12.6$ \\
\textbf{Ours (Shared)} & 64 & $\times$ & VGGT pose & 56.9 & 73.1 & 67.7 & 47.5 & 78.1 & 89.4 & 45.7 & \secondscore{65.5} & \pv{65.9} & $-0.4$ \\
\quad w/o reprojection loss & 64 & $\times$ & VGGT pose & 43.1 & 66.2 & 65.4 & 47.5 & 70.6 & 83.9 & 45.7 & 60.4\,{\scriptsize($-5.1$)} & \pv{64.1\,{\scriptsize($-1.8$)}} & $-3.7$ \\
\quad w/o stage 2 COT & 64 & $\times$ & VGGT pose & 56.3 & 70.6 & 67.8 & 49.3 & 48.4 & 54.1 & 51.4 & 56.9\,{\scriptsize($-8.6$)} & \pv{61.2\,{\scriptsize($-4.7$)}} & $-4.3$ \\
\quad  Stage 2 inference w/o evidence input & 64 & $\times$ & -- & 46.9 & 54.5 & 60.0 & 47.5 & 61.8 & 60.5 & 45.7 & 53.9\,{\scriptsize($-11.6$)} & \pv{60.9\,{\scriptsize($-5.0$)}} & $-7.0$ \\
\quad Stage 1 + rules$^{\dagger}$ & 64 & $\times$ & VGGT pose & 59.4 & 73.4 & 65.4 & 0.0 & 77.6 & 87.3 & 0.0 & -- & -- & -- \\
\addlinespace[2pt]
\textbf{Ours (Role-Specific)} & 64 & $\times$ & VGGT pose & 56.0 & 74.1 & 69.3 & 44.5 & 79.1 & 91.4 & 57.5 & \bestscore{67.4} & \pv{66.8} & $+0.6$ \\
\quad w/o reprojection loss & 64 & $\times$ & VGGT pose & 42.8 & 66.0 & 65.5 & 44.5 & 69.9 & 84.4 & 57.5 & 61.5\,{\scriptsize($-5.9$)} & \pv{64.3\,{\scriptsize($-2.5$)}} & $-2.8$ \\
\quad w/o stage 2 COT & 64 & $\times$ & VGGT pose & 65.7 & 62.0 & 68.7 & 54.6 & 65.7 & 77.3 & 55.5 & 64.2\,{\scriptsize($-3.2$)} & \pv{66.2\,{\scriptsize($-0.6$)}} & $-2.0$ \\

\quad Stage 2 inference w/o evidence input & 64 & $\times$ & -- & 36.8 & 58.8 & 62.5 & 44.5 & 36.0 & 44.0 & 57.5 & 48.6\,{\scriptsize($-18.8$)} & \pv{63.2\,{\scriptsize($-3.6$)}} & $-14.6$ \\
\quad Stage 1 + rules$^{\dagger}$ & 64 & $\times$ & VGGT pose & 58.6 & 74.2 & 67.4 & 0.0 & 79.7 & 91.4 & 0.0 & -- & -- & -- \\
\bottomrule
\vspace{-1.5em}
\end{tabular}}
\end{table*}

\subsection{Experiment Setup}
\paragraph{Benchmarks.}
We use ReVSI~\cite{zhang2026revsi} as our primary benchmark because it corrects object and geometric annotations, mitigates answer-distribution bias, and verifies question answerability under the evaluated frame budget.
Our final-answer evaluation uses test questions across seven spatial reasoning task families with a 64-frame input.
The videos are drawn from ScanNet~\cite{dai2017scannet}, ScanNet++~\cite{yeshwanth2023scannetpp}, ARKitScenes~\cite{baruch2021arkitscenes}, 3RScan~\cite{wald2019rio}, and MultiScan~\cite{mao2022multiscan}.
Numerical tasks use mean relative accuracy (MRA), multiple-choice tasks use accuracy, and the overall ReVSI score averages the seven task-family scores. We additionally report results on VSI-Bench~\cite{yang2024thinking}, which contains questions across eight tasks from 288 videos in ScanNet, ScanNet++, and ARKitScenes.
Its overall score averages the eight tasks after first averaging the three relative-direction difficulty levels.
For each model, we define $\Delta_{\text{VSI}} = S_{\text{ReVSI}} - S_{\text{VSI-Bench}}$ to reflect the cross-benchmark drop, with $S$ denoting the corresponding task-averaged score. We report $\Delta_{\mathrm{VSI}}$ to characterize cross-benchmark performance differences. Because the two benchmarks differ in task composition and evaluation data, we interpret this difference together with the bias analyses in Sec. \ref{sec:bias_analysis}.

\paragraph{Implementation details.}
We use Qwen3.5-9B~\cite{qwen2026qwen35} as the backbone for both stages, fine-tuning all language-model parameters with SFT, keeping the vision encoder frozen. The Stage~1 grounding model is trained on 6,882 grounding examples from VSI-590K~\cite{yang2025cambrians}, using 32 frames per video with $\lambda_{reproj}=0.05$ in \cref{eq:stage1_objective}. At inference, Stage~1 processes 32 of the 64 sampled frames, while VGGT-1B~\cite{wang2025vggt} estimates camera poses from all 64 frames for box fusion. The Stage~2 model is trained on a mixture of Stage~1 examples, {10,695 text-box CoT examples}, and {6,463 box-free video QA examples}.  The Stage~1 grounding model and the role-specific Stage~2 reasoning model are each trained for two epochs on a single NVIDIA H200 GPU using AdamW, with a lr of $2\times10^{-6}$, batch size 8, and cosine schedule with 5\% warmup. We evaluate two training configurations, shared and role-specific, for the two roles of 3D evidence grounding and evidence-conditioned reasoning. For the shared model, Stage~2 continues training the model obtained from Stage~1. For the role-specific model, the Stage~2 reasoning model is initialized and trained independently of the Stage~1 grounding model.

\begin{table*}[t]
\centering
\caption{\textbf{Stage~1 grounding on ReVSI object questions.} \bestlegend{Green}/\textbf{bold} and \secondlegend{yellow}/\underline{underlined}: best/second predicted results, excluding the GT upper bound, the open-vocab.\ detector reference and the w/o fusion variants. Point-cloud input is explicit 3D points. Geo.\ feat. is the geometry encoder whose latent features enter the model input.}
\label{tab:stage1}
\setlength{\tabcolsep}{4.5pt}
\small
\resizebox{\linewidth}{!}{%
\begin{tabular}{lcc|cc|cc|ccc|c}
\toprule
\multirow{3}{*}{Evidence source} & \multirow{3}{*}{\shortstack{3D point-cloud\\input}} & \multirow{3}{*}{\shortstack{Geo.\\feat.}} & \multicolumn{7}{c|}{Evidence quality (\%)} & Rule executor \\
 & & & Inst.\ F1 & \multicolumn{1}{c}{Multi} & \shortstack{Centre\\($<$0.25\,m)} & \multicolumn{1}{c}{\shortstack{Size\\($<$25\%)}} & Coverage & \shortstack{Matched\\IoU} & mIoU & Acc. \\
\midrule
VG-LLM-8B~\cite{zheng2025vgllm} & $\times$ & VGGT & 85.3 & 0.0 & 26.2 & 59.9 & 74.4 & 10.6 & 7.9 & 58.1 \\
VLM-IE3D-3B~\cite{li2026vlmie3d} & $\times$ & VGGT & 85.3 & 0.0 & 30.6 & 56.3 & 74.4 & 11.4 & 8.5 & 56.8 \\
GS-Reasoner~\cite{chen2025gsreasoner} & $\checkmark$ & Sonata & 81.2 & 9.0 & \bestscore{47.0} & \secondscore{69.8} & 68.7 & \bestscore{18.4} & 12.6 & 58.2 \\
\midrule
Ours w/o reprojection loss & $\times$ & $\times$ & 89.1 & 28.4 & 35.4 & 64.5 & 83.2 & 12.3 & 10.3 & 66.9 \\
Ours (Shared), w/o fusion & $\times$ & $\times$ & 90.0 & 39.6 & 37.8 & 69.1 & 85.1 & 14.4 & 12.2 & 71.6 \\
Ours (Shared) & $\times$ & $\times$ & \secondscore{90.0} & \secondscore{39.6} & 41.5 & 68.9 & \bestscore{85.1} & 15.4 & \secondscore{13.1} & \secondscore{72.6} \\
Ours (Role-Specific), w/o fusion & $\times$ & $\times$ & 90.3 & 40.3 & 38.9 & 71.4 & 85.0 & 15.2 & 12.9 & 73.6 \\
Ours (Role-Specific) & $\times$ & $\times$ & \bestscore{90.3} & \bestscore{40.3} & \secondscore{42.1} & \bestscore{71.0} & \secondscore{85.0} & \secondscore{16.2} & \bestscore{13.8} & \bestscore{74.3} \\

\midrule
Ground-truth boxes (upper bound) & -- & -- & 100 & 100 & 100 & 100 & 100 & 100 & 100 & 94.8 \\
Open-vocab.\ 2D detector + SAM~2 + VGGT lifting & $\checkmark$ & $\times$ & 87.2 & 32.1 & 46.8 & 59.3 & 87.2 & 19.2 & 16.7 & 51.1 \\
\bottomrule
\vspace{-1.6em}
\end{tabular}}
\end{table*}

\begin{figure*}[t]
\centering
\includegraphics[width=\linewidth]{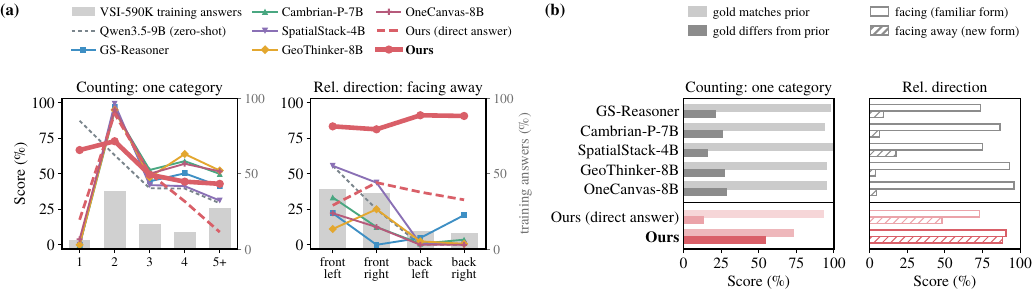}
\vspace{-2em}
\caption{\textbf{Answer-frequency and question-form bias on ReVSI.} (a)~Score per gold answer (lines) and its distribution among the VSI-590K training answers (grey bars). (b)~Left: counting where the gold answer matches the training prior (light) or differs from it (dark). Right: relative direction on the form shared with VSI-Bench (hollow) or added by ReVSI (hatched). Ours (direct answer) is the same model without evidence grounding.}
\vspace{-1em}
\label{fig:ood_gap}

\end{figure*}

\begin{figure}[t]
\centering
\includegraphics[width=\linewidth]{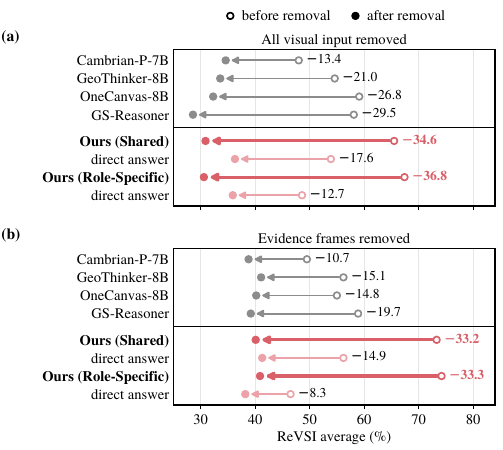}
\caption{\textbf{ReVSI average before (hollow) and after (filled) removing visual input.} Numbers give the change of score. (a)~All visual input removed. (b)~Evidence frames removed from all 64 frames. Evidence frames show an object the answer needs.
}
\vspace{-1.5em}
\label{fig:blind}
\end{figure}

\subsection{Main Results}

Tab.~\ref{tab:main} demonstrates the effectiveness of our evidence-grounded spatial reasoning framework. Our shared model achieves state-of-the-art performance on ReVSI with an average accuracy of \emph{65.5}, while our role-specific model further improves it to \emph{67.4}, surpassing the strongest baseline by \emph{6.5} points. The improvements are particularly strong in relational spatial reasoning, especially relative direction and relative distance, where our method achieves \emph{91.4} and \emph{79.1}, respectively. These improvements show the effectiveness of explicitly grounding spatial evidence to support geometric reasoning across video frames. A particularly significant observation is the contrasting behavior across benchmarks: several specialized spatial models exhibit substantial performance degradation on ReVSI, with drops of up to \emph{21.8} points despite their strong performance on VSI-Bench. In contrast, our models maintain nearly unchanged performance across both benchmarks while achieving substantially higher ReVSI accuracy. This comparison shows that our two stage approach has relatively less indications of overfitting on the training distribution.

\subsection{Task-Driven Evidence Grounding Evaluation}

\Cref{tab:stage1} evaluates the quality of Stage~1 spatial evidence and its effectiveness in downstream rule-based reasoning. Following \cref{eq:rule_chain_target}, the rule executor answers spatial questions using predicted 3D boxes and predefined geometric rules. Both our shared and role-specific models achieve the highest reasoning accuracy, demonstrating that their predicted evidence better preserves the spatial relationships required for answering. Metric definitions are provided in the supplementary material. Our models achieve the strongest Inst.\ F1 and Multi-object retrieval scores, emphasising the importance of recovering the correct set of task-relevant instances. Remarkably, higher geometric overlap does not necessarily mean better spatial reasoning. The open-vocabulary detection pipeline achieves the highest coverage and mIoU, but produce duplicate predictions for the same physical instance. Such redundant predictions can yield high IoU scores while introducing incorrect instance counts and ambiguities in downstream geometric computation. Similarly, GS-Reasoner achieves competitive localization precision, as reflected by its centre accuracy and matched IoU, but its lower coverage and multi-instance accuracy leave essential spatial evidence incomplete. In another word, GS-Reasoner has high quality 3D box once the detection is successful, but the success rate is low. In contrast, our method prioritizes {instance completeness and unambiguous object grounding} while maintaining reliable geometry, producing substantially more effective evidence for downstream spatial reasoning.

\begin{figure*}[t]
\centering
\includegraphics[width=\linewidth]{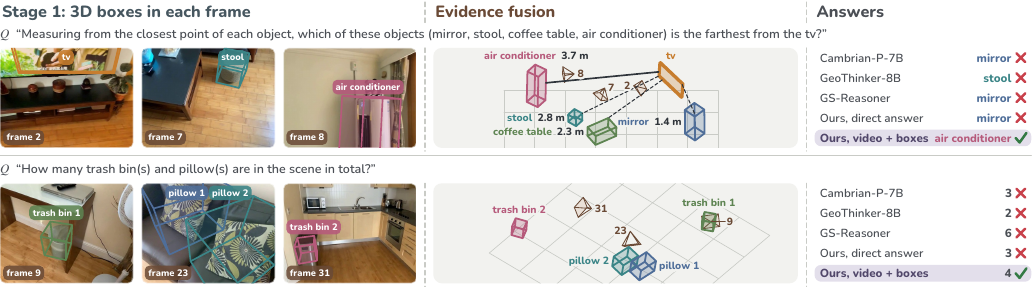}
\caption{\textbf{Two ReVSI inference examples.} Frame-local boxes are aligned and fused with VGGT poses. Top: farthest-object comparison. Bottom: two-category counting.
}
\label{fig:inference_case}
\vspace{-1em}
\end{figure*}
\subsection{\texorpdfstring{Ablation}{Ablation}}
\Cref{tab:main} disentangles the contributions of evidence grounding and evidence-conditioned reasoning. \emph{W/o Stage~2 CoT} trains Stage~2 to predict final answers directly from the video, question, and Stage~1 boxes, without supervising intermediate geometric calculations. This reduces ReVSI performance by 8.6 and 3.2 points for the shared and role-specific models, respectively, particularly on relational reasoning. \emph{Baseline fine-tuned with direct answers} instead fine-tunes the pretrained VLM using only final-answer supervision, without either stage, resulting in a 13.1-point drop compared with our role-specific model. These results demonstrate the complementary importance of learning what evidence to ground and how to reason from it.

We further examine how Stage~2 uses the recovered evidence. \emph{Stage~1 + rules} replaces the learned Stage~2 with a deterministic rule executor, achieving comparable performance on the five box-supported tasks but failing on unsupported tasks such as room size and route planning. This shows the flexibility of VLM-based reasoning, which can leverage both geometric evidence and visual context. Conversely, \emph{Stage~2 w/o evidence input} removes the predicted boxes only at inference, keeping the video and question, and reduces ReVSI performance by 11.6 and 18.8 points for the shared and role-specific models. These results indicate that Stage~2 effectively utilizes explicit spatial evidence rather than relying solely on the video. Finally, \emph{w/o reprojection loss} sets $\lambda_{\mathrm{reproj}}=0$ in the Stage~1 objective, reducing ReVSI performance by 5.1 and 5.9 points. The degradation presents the importance of multi-view geometric consistency for reliable evidence grounding.

\subsection{\texorpdfstring{Generalization Beyond Dataset Priors}{Generalization Beyond Dataset Priors}}
\label{sec:bias_analysis}
Fig.~\ref{fig:ood_gap}(a) compares the answer distribution in VSI-590K training data (gray bars) with model accuracy on ReVSI for each ground-truth answer (lines). Existing methods exhibit accuracy trends closely aligned with training frequencies, favoring common answers while struggling with less frequent ones. Our direct-answer baseline shows similar behavior, whereas our full method maintains more balanced performance, particularly across relative directions. This indicates that explicit spatial evidence learning reduces reliance on answer-frequency shortcuts. 

Fig.~\ref{fig:ood_gap}(b) further examines two forms of dataset bias. Answer-prior bias (left) separates counting questions according to whether their ground-truth answers agree with or contradict the dominant training prior for the queried object category. Existing methods perform well when the prior is correct but degrade sharply when it is wrong, revealing their reliance on statistical shortcuts. This contrast is particularly pronounced in our direct-answer baseline. In comparison, our full method maintains substantially higher accuracy on prior-conflicting samples, narrowing the performance gap. Question-form bias (right) compares familiar formulations with new forms introduced by ReVSI. While existing methods degrade on new formulations, ours maintains nearly identical performance. Together, these results demonstrate that two stage learning framework enables spatial reasoning beyond memorized answer priors and familiar question patterns.

\subsection{\texorpdfstring{Answering without Visual Evidence}{Answering without Visual Evidence}}

We investigate whether our improvements arise from visual evidence or language priors by selectively removing visual inputs (Fig.~\ref{fig:blind}). Removing all visual information largely eliminates our performance advantage, bringing our models to a similar accuracy range as the baselines. More importantly, removing only the frames containing the queried objects causes a substantial performance drop of over {33 points}, while removing an equal number of irrelevant frames has little effect. This contrast is much stronger for our models than for the baselines and their direct-answer variants, demonstrating that our reasoning process relies on question-relevant visual evidence instead of statistical shortcuts. These findings establish evidence grounding as the key source of our performance gains.

\subsection{\texorpdfstring{Qualitative Examples}{Qualitative Examples}}

\Cref{fig:inference_case} illustrates how task-relevant 3D evidence supports two complementary forms of spatial reasoning. In the farthest-object example, frame-local boxes are aligned and fused into a common coordinate frame, and the resulting distances preserve the ground-truth ordering of the candidates, enabling the correct comparison. In the two-category counting example, Stage~1 recovers instances from both queried categories, while instance-wise fusion consolidates repeated observations before counting one fused box per instance. These examples make the supporting evidence and the geometric basis of each answer directly inspectable.
\section{Conclusion}
We presented Thinking with Spatial Evidence, a framework that unifies task-driven 3D evidence grounding with evidence-conditioned reasoning for video spatial question answering. The model predicts question-relevant oriented 3D boxes, aligns and fuses them using estimated camera poses, and learns geometric computation through rule-supervised reasoning. Our results show that explicit evidence grounding and geometric reasoning enable more reliable spatial understanding than model trained with direct answering. Our model shows lower dataset bias through question-bias analysis and blind VLM evaluation.

\noindent\textbf{Limitations.}
Our box evidence covers only object-centric questions, and our models trail the strongest baselines on room size and route planning (\cref{tab:main}). Box fusion also relies on VGGT poses.

\clearpage
\section*{Acknowledgment}
This research was partially funded by a collaboration project between VIVO and INSAIT on scene understanding and editing.
Research was also partially funded by the Ministry of Education and Science of Bulgaria (support for INSAIT, part of the Bulgarian National Roadmap for Research Infrastructure).

\section*{LLM Usage Statement}
Generative AI tools, including Claude and ChatGPT, assisted with literature review, hypothesis and architecture development, experimental planning, implementation, result interpretation, figure layout, and manuscript drafting.
The numerical results reported here come from recorded experiments rather than generated estimates.
The manuscript distinguishes measured results from implemented but unevaluated variants.
The authors are responsible for final verification of the claims, citations, code, reported results, and disclosure.

\makeatletter\global\@colroom\@colht\global\vsize\@colht\makeatother
{\small
\setlength{\bibsep}{0pt plus 1pt} 
\bibliographystyle{ieeenat_fullname}
\bibliography{qa_boxes/references}
}

\end{document}